%% file: main.tex
\documentclass{article}

\usepackage[preprint]{neurips_2024}

\usepackage[utf8]{inputenc}
\usepackage[T1]{fontenc}
\usepackage{courier}
\usepackage{hyperref}
\usepackage{url}
\usepackage{booktabs}
\usepackage{amsfonts}
\usepackage{amsmath}
\usepackage{microtype}
\usepackage{xcolor}
\usepackage{graphicx}

\hypersetup{
  colorlinks=true,
  linkcolor=blue!55!black,
  citecolor=blue!55!black,
  urlcolor=blue!55!black
}

\makeatletter
\renewcommand{\@noticestring}{Preprint.}
\makeatother
\title{Where Does Word Error Rate Improve?\\
A Prompt-Level Audit of Mathematics Narration\\
in Senegalese French}
\author{Papa Séga WADE\\\texttt{papa-sega.wade@m4x.org}}
\hypersetup{pdfauthor={Papa Séga WADE},pdftitle={Where Does Word Error Rate Improve? A Prompt-Level Audit of Mathematics Narration in Senegalese French}}
\begin{document}
\maketitle

\begin{abstract}
Can a lower word error rate tell an educator whether a synthetic voice reads mathematics more reliably? We study one Senegalese French instructor using 4.36 and 14.18 hours of curated lessons. We compare 37 speech synthesis configurations across Qwen3-TTS, VoxCPM2 and Kokoro on 16 identical prompts. For two Qwen checkpoints, mean word error rate falls from 3.72\% to 0.81\%. Yet the rates match on each of seven prompts targeting formulas, vectors and numbers. Two introductions and a closing account for 90\% of the reduction. Three mathematical prompts produce a transcription mismatch under every configuration. These patterns identify where an educator should review the audio, although a mismatch can originate in speech recognition. We propose reporting expression-focused errors separately from recurring lesson language and testing whether listeners can reconstruct the intended notation.
\end{abstract}

\section{Why audit a lesson one prompt at a time?}

A teacher recording a geometry lesson can repeat the channel greeting across hundreds of videos. A point labelled $B'$ may occur only once. If a synthesis system learns the greeting but drops the prime, an average over the script can improve even as a learner draws the wrong construction. Those two errors have different instructional costs.

Research on spoken mathematics has tested explicit rules for resolving ambiguity in auditory expressions \citep{isaacson2014}. Work on instructional video also examines how learners coordinate spoken explanation with visual activity \citep{mayer2020}. Both perspectives matter when an instructor adapts a voice model to existing lessons. A recognizer can transcribe a familiar phrase consistently without establishing that a listener understood which terms belong under a fraction bar.

We study this problem through the \href{https://www.youtube.com/@mathspsw}{MathsPSW channel}, where one instructor teaches mathematics in Senegalese French. An \href{https://youtu.be/fh-qrncjD5g?si=Ut5OCyEalPWPrvjm}{end-to-end video example} illustrates the production context. It contributes no learner outcomes to the analysis.

We ask two questions. Where in a lesson does the observed reduction in transcription error occur? Do the configurations with the lowest errors also best match the instructor's voice and timing? Our contribution is a paired audit that separates recurring speech from expression-bearing prompts, traces aggregate gains to individual sentences and identifies a small set of recurring discrepancies for human review. The unit of analysis is a prompt spoken in one instructor's voice. We make no population claim about Senegalese French.

\section{Data and experimental design}

\subsection{From published lessons to training partitions}

The initial archive contains 1,825 clips (5.40 hours) from 36 videos. We partition by source video to avoid sharing adjacent segments across splits. Two videos supply 102 reserved clips and four supply 174 validation clips for the curated runs. Filtering removes 84 clips from the remaining 30 videos, leaving 1,465 clips (4.355 hours). The larger collection adds 3,174 clips from 69 further videos. We verified disjoint video identifiers across the resulting 99 training, four validation and two reserved videos. Recurring language can still cross these boundaries.

\begin{table}[htbp]
\centering
\caption{Corpus partitions by stage. Each cell reports clips (source videos). The initial archive totals 5.40 hours including the reserved clips. The curated training partitions contain 4.355 and 14.178 hours respectively.}
\label{tab:corpus}
\begin{tabular}{lrrr}
\toprule
Stage & Training & Validation & Reserved \\
\midrule
Initial & 1,723 (34) & --- & 102 (2) \\
Curated (v2 and v3) & 1,465 (30) & 174 (4) & 102 (2) \\
Expanded (v4) & 4,639 (99) & 174 (4) & 102 (2) \\
\bottomrule
\end{tabular}
\end{table}

Table~\ref{tab:corpus} distinguishes clips reassigned to validation from clips excluded during cleaning. The initial transcripts lack punctuation in 32.7\% of clips. The pipeline uses a prompted Whisper transcription and a French wav2vec-style recognizer to compare candidate texts, flags acoustic disagreements and screens for abrupt boundaries. Among the 84 exclusions, 29 involve disagreement between recognizers and 31 involve unpunctuated clips cut at both ends. The pipeline retains 13 training clips with channel branding. Recurring phrases therefore offer a useful check on how much the headline result depends on familiar material.

A deterministic French text normalizer expands notation before synthesis. For example, $x'^2$ becomes \emph{x prime au carré} and the channel name becomes \emph{Maths pé esse double vé}. This representation makes the verbalization inspectable. It also introduces a failure point before synthesis: if a rule omits grouping, an accurate reading of the expanded text can still misrepresent the original expression.

\subsection{Model variants and comparison scope}

We examine all 37 configurations in the archived evaluation. Appendices~\ref{app:compute} and~\ref{app:replay} detail hardware, training and evaluation. Several share a training trajectory or differ only in inference conditioning. They are correlated observations, not independent replications.

\begin{itemize}
\item Qwen3-TTS 1.7B \citep{hu2026qwen3tts} contributes 15 checkpoints. The initial series uses the original transcripts. Versions 2 and 3 use the same 4.36 hours for six epochs, with learning rates $3\times10^{-6}$ and $2.5\times10^{-6}$ respectively. Version 3 changes the reference recording and runs the speaker encoder in evaluation mode. Version 4 trains for five epochs on 14.18 hours at $2.5\times10^{-6}$ with a new 9.30-second reference.
\item VoxCPM2 contributes 17 configurations spanning training steps, reference audio, prompt continuation and a comparison without low-rank adaptation. The curated run uses rank-32 adapters at learning rate $10^{-4}$ for 1,200 steps on 4.36 hours. We cite the underlying model family and adaptation method \citep{zhou2025voxcpm,hu2022lora}.
\item Kokoro-82M contributes five second-stage checkpoints from a two-stage adaptation on 14.18 hours. Its French phoneme front end and StyleTTS2-based training \citep{li2023styletts2} provide a smaller-model comparison. We did not benchmark inference latency.
\end{itemize}

These runs compare practical production choices. Changes to reference audio, learning rate, training volume and encoder behavior prevent attribution of a difference to any one intervention.

\subsection{Reconstructing a matched evaluation}

The evaluation archive contains 888 outputs: 24 for each configuration. We checked the stored reference strings by prompt identifier. Seven of the eight excerpts sourced from reserved videos differ between the ten initial configurations and the remaining 27. Some differences involve wording. We exclude all eight excerpts from the primary analysis to keep a single benchmark with identical inputs. This leaves 592 outputs on 16 authored prompts. The reserved recordings still provide a speaker reference.

We group prompts by their original task labels. The expression group contains two algebra prompts, three vector and prime prompts and two number prompts. The nine others include three channel openings or closings, three teaching transitions, two rhetorical questions and one contrast. This exploratory partition describes the intended challenge. Other prompts can also contain mathematical vocabulary.

\paragraph{Transcription.}
Whisper large-v3-turbo \citep{radford2023robust} transcribes each output with a mathematics prompt. The scorer applies the same domain rules, including known recognition corrections, to the reference and hypothesis, lowercases them and removes punctuation. For prompt $i$, $w_i$ is word edit distance divided by reference word count. We report $100\sum_i w_i/n$ so that every prompt has equal weight. The denominator is the normalized spoken script. Neither semantic equivalence nor fidelity to the source notation is directly scored. Reusing the recognizer family and correction rules in curation and assessment can favor familiar renderings.

\paragraph{Voice and timing.}
We compute mean cosine similarity to a normalized centroid of speaker embeddings from WavLM-Base-Plus-SV \citep{chen2022wavlm}. The reference uses the first 20 reserved clips lasting 5--14 seconds. Rate is input characters per second of audio. Silence is the share of 25-ms frames at 10-ms intervals below 12\% of utterance RMS energy. This measure includes quiet sounds and boundary silence. The reference averages 13.73 characters/s and 0.344 silence on different texts. We exclude historical pitch and composite rankings because the archived pitch routine pairs energy and pitch frames by index despite different hop sizes (160 and 256 samples).

\section{Results}

\begin{table}[t]
\centering
\caption{Matched results for illustrative configurations. WER is a percentage. The seven expression prompts and nine other prompts partition the 16 inputs. SIM is speaker cosine similarity, rate is characters/s and quiet is the low-energy frame fraction. Epochs (e) start at zero; s denotes training step.}
\label{tab:main}
\small
\setlength{\tabcolsep}{4pt}
\begin{tabular}{lrrrrrr}
\toprule
& \multicolumn{3}{c}{Mean WER (\%)} & \multicolumn{3}{c}{Voice and timing}\\
\cmidrule(lr){2-4}\cmidrule(lr){5-7}
Configuration & All & Expression & Other & SIM & Rate & Quiet\\
\midrule
Qwen initial, e4 & 3.72 & 1.85 & 5.17 & 0.9704 & 16.67 & 0.257\\
Qwen v2, e4 & 0.94 & 1.47 & 0.53 & 0.9529 & 15.01 & 0.326\\
Qwen v3, e3 & 0.81 & 1.85 & 0.00 & 0.9691 & 16.70 & 0.250\\
Qwen v4, e2 & 1.11 & 1.85 & 0.53 & 0.9794 & 16.53 & 0.316\\
VoxCPM2 v2, s1000 + ref & 1.48 & 2.28 & 0.86 & 0.9594 & 17.74 & 0.269\\
Kokoro v4, e3 & 1.74 & 3.30 & 0.53 & 0.9687 & 14.60 & 0.343\\
\bottomrule
\end{tabular}
\end{table}

\subsection{Four sentences explain the entire observed reduction}

Table~\ref{tab:main} revisits the initial Qwen epoch 4 and v3 epoch 3 comparison that motivated this audit. We selected these checkpoints after inspecting results. The initial model has nonzero WER on eight prompts and v3 on four. On the seven expression prompts, the two models have exactly the same stored WER for each item, even when the recognized strings differ. Both average 1.85\%. On the other nine prompts, mean WER falls from 5.17\% to zero.

The two openings contribute reductions of 17.86 and 10.00 percentage points in their individual WERs. The closing contributes 13.89 and one rhetorical question contributes 4.76. Because the overall statistic weights each sentence equally, the three branded prompts account for $41.75/46.51=89.8\%$ of the total reduction. Removing these three reduces the mean advantage from 2.91 to 0.37 percentage points. This calculation attributes the difference to sentences; it cannot identify which part of training produced it.

For a sensitivity analysis we resample the 16 paired prompt indices with replacement 20,000 times (NumPy seed 42). The percentile interval from the 2.5th to 97.5th percentile for v3 minus initial WER is $[-5.95,-0.60]$ percentage points. This describes dependence on the observed mix of prompts. Only four pairs differ, giving an exact two-sided signed-rank $p=0.125$ (Appendix~\ref{app:pairs}). It does not account for checkpoint selection, training seeds, speaker variability or repeated language within the benchmark. The initial epoch 0 checkpoint already scores 2.02\%, illustrating the sensitivity to the chosen comparator.

\begin{figure}[t]
\centering
\includegraphics[width=\linewidth]{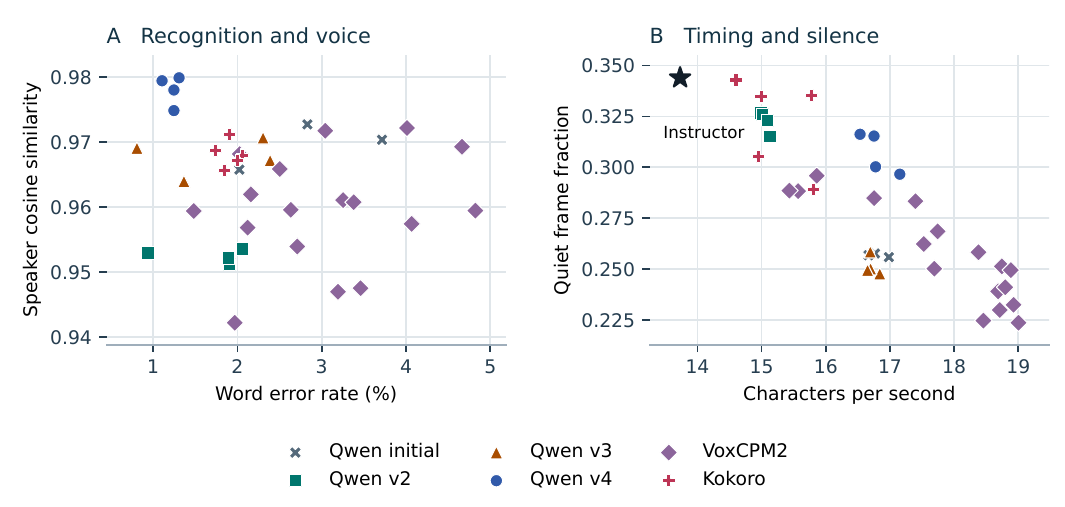}
\caption{Each panel shows the same 37 configurations on 16 matched prompts. Left: lower WER and higher speaker similarity place a configuration toward the upper left. Right: the star summarizes 20 recordings of the instructor on different texts. Several checkpoints overlap.}
\label{fig:voice}
\end{figure}

\begin{figure}[htbp]
\centering
\includegraphics[width=\linewidth]{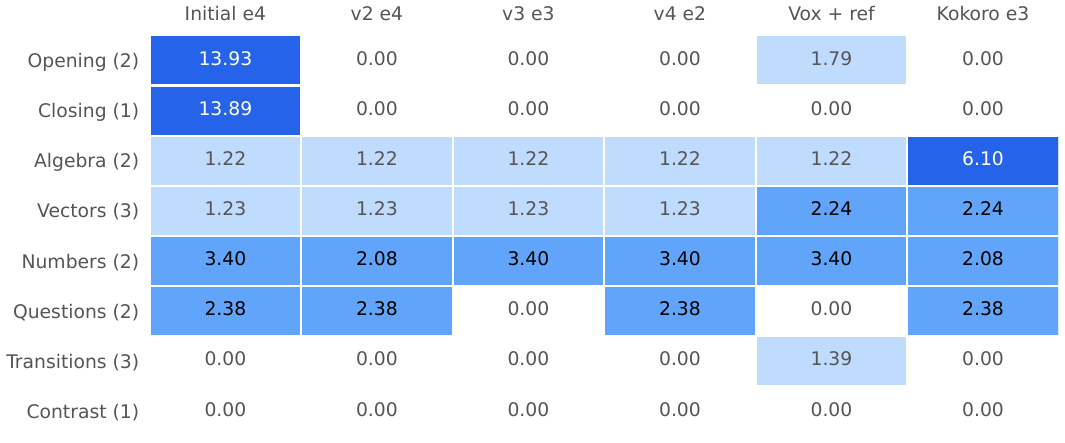}
\caption{Mean WER (\%) by prompt category for the six configurations in Table~\ref{tab:main}. The first four columns are Qwen checkpoints. Parentheses give prompt counts. White denotes zero. Blue shading separates positive rates up to 2\%, above 2\% through 5\%, and above 5\%. Each row gives equal weight to its prompts.}
\label{fig:categories}
\end{figure}

\subsection{Which expressions distinguish the selected voices?}

Figure~\ref{fig:categories} breaks down the seven expression prompts into algebra, vectors and numbers. Across the four selected Qwen checkpoints, the algebra and vector means stay at 1.22\% and 1.23\%, respectively. The difference between v2 epoch 4 and v3 epoch 3 comes entirely from the two number prompts. Here v2 averages 2.08\% and v3 averages 3.40\%. Weighting their 1.32-point gap by two of seven prompts accounts for the 0.38-point difference in expression WER in Table~\ref{tab:main}.

Kokoro epoch 3 matches the selected v2 checkpoint on numbers but reaches 6.10\% on algebra. A review restricted to the number prompts would miss this difference. The categories guide the choice of examples for listening tests. With only one to three prompts per category, we cannot estimate performance across a curriculum from these cells.

\subsection{Voice similarity and pacing lead to different choices}

Figure~\ref{fig:voice} shows all configurations to expose the variation within a model family. Qwen v3 epoch 3 has the lowest mean WER. Moving to v4 epoch 2 increases similarity from 0.9691 to 0.9794 while mean WER rises by 0.30 points. Qwen v2 epoch 4 has lower expression WER than either checkpoint in this comparison. With only seven expression prompts, a single word can change that ordering.

The timing panel shows a second distinction. Across the four evaluated v2 checkpoints, mean input rate ranges from 14.99 to 15.13 characters/s. All four v3 checkpoints exceed 16.65 characters/s, even though the two runs share the same training clips. The reference recording, encoder behavior and learning rate changed together. A controlled comparison would vary only the reference and synthesize the same prompts with fixed decoding settings.

For a teacher synchronizing a derivation with handwriting, timing matters alongside recognition. Kokoro epoch 3 averages 14.60 characters/s and a quiet fraction of 0.343. Its quiet fraction is close to the instructor's aggregate reference, yet expression WER reaches 3.30\%. Two recordings can spend the same fraction of time in silence while pausing on opposite sides of an operator. Testing alignment would require time-stamped mathematical boundaries.

\begin{figure}[t]
\centering
\includegraphics[width=.94\linewidth]{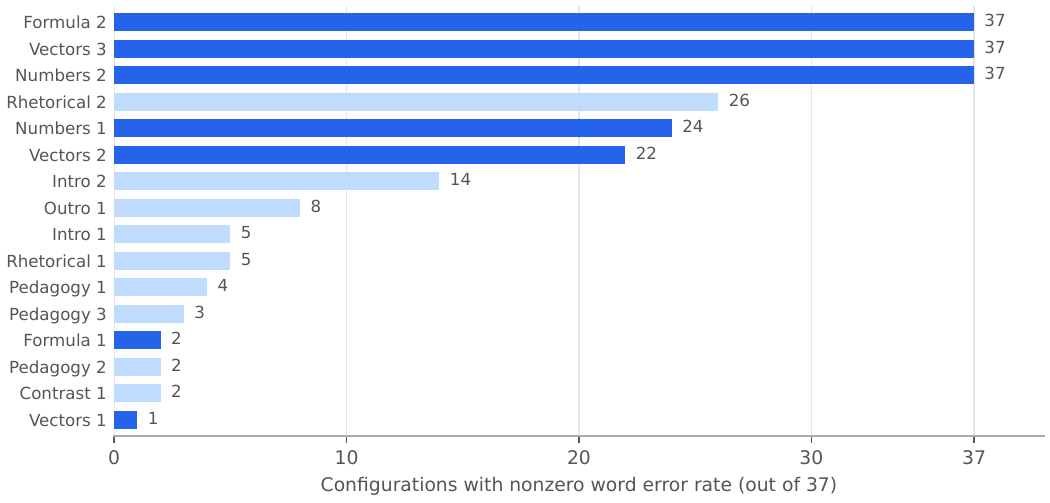}
\caption{How often does a prompt trigger a mismatch? Bars count configurations with at least one normalized word error. Dark blue marks the seven formula, vector and number prompts. Counts include related checkpoints and measure recurrence across the archive.}
\label{fig:errors}
\end{figure}

\subsection{Recurring mismatches identify what to listen to}

Of 229 outputs with nonzero WER, 160 occur on expression prompts (160/259 versus 69/333 for the other prompts). As Figure~\ref{fig:errors} shows, three prompts trigger a mismatch in all 37 configurations. Their paired texts suggest different review tasks:

\begin{itemize}
\item Formula 2 names Viète. For Qwen v3 epoch 3 the transcript renders the name as \emph{Viette}. A spelling difference can survive normalization even if a listener hears the intended name.
\item Vectors 3 invokes Chasles. The recognizer produces \emph{Chassel} for the initial Qwen example and \emph{Schastl} for v3. Both score 3.70\% WER. A reviewer should check the proper name separately from the vector coefficients.
\item Numbers 2 includes \emph{moins trois demis}. The v3 transcript contains \emph{moins 3, demi}. To check the consequence, ask listeners to write the lower endpoint of the interval and compare their answers with $-3/2$.
\end{itemize}

These examples come from stored transcripts. Listening and notation recovery are necessary to distinguish a synthesis error from a recognition or spelling error.

\subsection{Does validation loss predict the lowest transcription error?}

\begin{figure}[htbp]
\centering
\includegraphics[width=\linewidth]{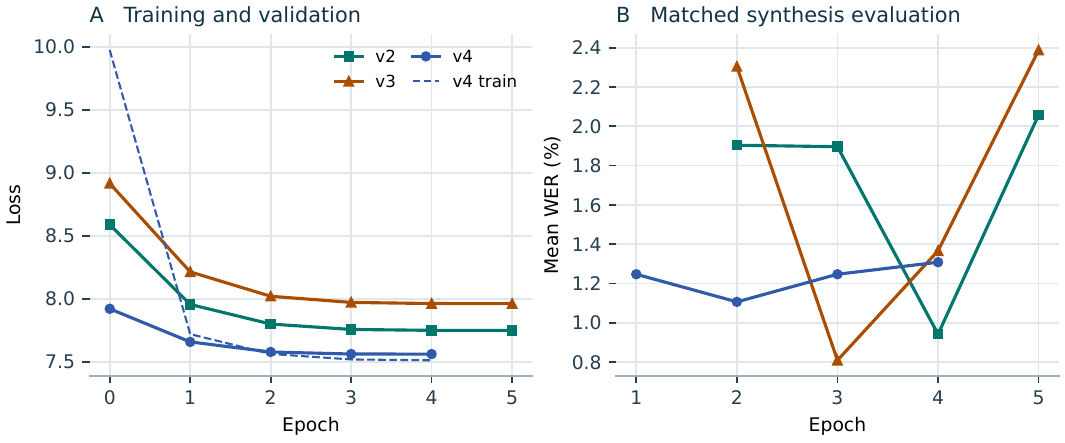}
\caption{Qwen checkpoint trajectories. Left: solid lines show validation loss on the same four reserved validation videos (174 clips). The dashed line shows v4 training loss. Right: only epochs with archived synthesis outputs appear. Each point averages WER over the same 16 prompts.}
\label{fig:training}
\end{figure}

Validation loss and prompt WER favor different epochs in two of the three runs (Figure~\ref{fig:training}). In v3 the lowest validation loss occurs at epoch 5 (7.9607), where WER is 2.39\%. Two epochs earlier, loss is slightly higher (7.9703) and WER is 0.81\%. In v4, loss decreases from 7.5768 at epoch 2 to 7.5602 at epoch 4 while WER rises from 1.11\% to 1.31\%. For v2 both minima coincide at epoch 4 among the evaluated checkpoints.

These trajectories illustrate a selection problem. The validation objective covers recorded speech across lessons, whereas the synthesis benchmark emphasizes a few recurring forms. For future runs, we would select checkpoints on a separate development set containing both expressions and ordinary speech, freeze the selection rule and evaluate once on unseen lessons. Choosing the lowest WER on the present benchmark would reuse the same prompts for selection and reporting.

\section{Implications for educational use}

\paragraph{A review procedure for authors.}
Before rendering a lesson, record the intended expression alongside its spoken expansion. Check primes, signs and fraction scope against the displayed notation. After synthesis, route recurring mismatches to a teacher and sample apparently correct readings as well. A recognizer that shares the system's normalization rules can miss the same ambiguity. Keep branding in a separate report so that a better welcome message cannot dominate a decision about equation narration.

\paragraph{A learner study to test the interpretation.}
A follow-up could compare instructor recordings and synthetic readings of unseen, teacher-verified expressions. Counterbalance voices across learners so that each learner hears each expression only once. First ask learners to reconstruct the notation from audio alone. Then use a separate set of narrated worked examples with identical visuals and ask learners to solve a transfer problem. Score sign, exponent, prime and scope errors separately using blinded raters. Analyze variation by learner and item. This design separates auditory decoding from the ability to apply a procedure. No learner or listener results are available here.

\paragraph{Scope and responsible use.}
The recordings come from the instructor's own published channel. This single-speaker study cannot establish regional accent fidelity, learner preference or accessibility benefits. The archived real-versus-synthetic listening kit is a binary detection task; no ratings have been collected for this analysis. Any deployment should disclose synthetic narration, restrict access to voice weights and obtain separate permission for redistribution. A learner study would require appropriate ethics review and participant consent before recruitment.

\section{Conclusion}
The average WER improvement in the focal comparison comes entirely from four prompts outside the expression group. Reporting errors by instructional function changes which claims the evidence supports. For this instructor, the next validation target is whether a learner can recover the intended mathematics from an unfamiliar spoken example.

\bibliographystyle{abbrvnat}
\bibliography{refs}

\appendix
\section{Sensitivity to configuration and prompt selection}

Table~\ref{tab:ranges} gives the full observed ranges. The initial Qwen checkpoint used in the focal comparison has the highest overall WER of its three evaluated epochs and the lowest expression WER in that series. The v3 checkpoint has the lowest overall WER of its four epochs. These choices favor a large headline contrast. Across the four v4 checkpoints, overall WER varies by only 0.20 points. Each range describes the available checkpoints; its width depends on how many training steps and conditioning modes were evaluated.

\begin{table}[h]
\centering
\caption{Minimum and maximum prompt-mean WER (\%) in each series. The two columns can reach their extrema at different checkpoints.}
\label{tab:ranges}
\begin{tabular}{lrrr}
\toprule
Series & Configurations & All 16 & Expression 7\\
\midrule
Qwen initial & 3 & 2.02--3.72 & 1.85--3.27\\
Qwen v2 & 4 & 0.94--2.06 & 1.47--2.76\\
Qwen v3 & 4 & 0.81--2.39 & 1.85--2.55\\
Qwen v4 & 4 & 1.11--1.31 & 1.85--2.17\\
VoxCPM2 & 17 & 1.48--4.82 & 2.25--7.15\\
Kokoro & 5 & 1.74--2.06 & 3.30--3.89\\
\bottomrule
\end{tabular}
\end{table}

\paragraph{What counts as mathematical language?}
The rhetorical prompt that changed asks, in French, why parentheses were inserted to avoid sign errors during expansion. It has mathematical content even though its task label is rhetorical. Moving it into the expression group changes the average reduction in that group from zero to $4.76/8=0.595$ points. The attribution to the three branded prompts remains unchanged. This distinction motivates annotating individual expressions and their role in a solution rather than relying solely on sentence categories.

\section{Paired differences on the common prompts}
\label{app:pairs}

Table~\ref{tab:pairs} revisits ten exploratory contrasts on the 16 texts shared by all configurations. Each row subtracts the second configuration from the first. The intervals use the same paired bootstrap draws as the main comparison. All deltas are calculated from per-prompt measurements before rounding the displayed means.

\begin{table}[htbp]
\centering
\caption{Differences in mean WER (percentage points), similarity, rate (characters/s) and quiet fraction. The interval is the 95\% percentile bootstrap interval for mean WER difference. $m$ counts nonzero WER differences among 16 pairs. The exact two-sided Wilcoxon signed-rank $p$ values are unadjusted.}
\label{tab:pairs}
\small
\setlength{\tabcolsep}{3.5pt}
\begin{tabular}{lrrrrrrr}
\toprule
Contrast & $\Delta$WER & Interval & $m$ & $p$ & $\Delta$SIM & $\Delta$Rate & $\Delta$Quiet\\
\midrule
\input{paired.tex}
\end{tabular}
\end{table}

Initial, v2, v3 and v4 refer to Qwen epochs 4, 4, 3 and 2, respectively. K is Kokoro epoch 3. Vox denotes VoxCPM2 v2 step 800 with prompt continuation. This variant serves as the prompt-conditioned comparison here. Table~\ref{tab:main} instead includes the reference-conditioned step 1000 model.

\paragraph{Why the interval and test differ.}
The bootstrap resamples all 16 observed differences, including zeros. In the focal contrast, the four changes all favor v3. A bootstrap sample can contain only improvements and ties. Under the signed-rank null of independent, symmetric differences, each nonzero difference can instead take either sign. We omit zeros, average ranks tied in absolute value and enumerate all $2^m$ sign assignments. With four changes, two of the 16 assignments are as extreme as the observed sum of signed ranks. This explains why the interval excludes zero while the exact test yields $2/16=0.125$. These prompts were hand-selected and share recurring language. We treat both summaries as exploratory diagnostics.

\paragraph{Reproduction.}
The analysis script \texttt{analyze\_prompts.py} joins the archived item records to the authored benchmark by identifier, checks text equality, and computes statistics from stored per-item rates rounded to four decimal places. To reproduce the primary contrast, subtract the initial epoch 4 vector from the v3 epoch 3 vector in benchmark order. Resample whole differences, retaining ties. For the recurrence plot, count positive rates separately for each prompt across all configurations. A count of 37 means that every configuration produced some mismatch on that prompt; the mismatched words may differ.

\clearpage
\section{Complete matched results}
\label{app:all}
\begin{table}[h]
\centering
\caption{All 37 configurations grouped by archive identifier. WER columns report prompt means in percent. CER is the mean character error rate (\%) on all 16 prompts. SIM is mean speaker cosine similarity, rate is characters per second and quiet is the fraction of low-energy frames. For each row, the unrounded overall WER is the weighted mean of the expression and other columns with weights $7/16$ and $9/16$.}
\label{tab:all}
\small
\setlength{\tabcolsep}{3pt}
\begin{tabular}{lrrrrrrr}
\toprule
 & \multicolumn{3}{c}{Mean WER (\%)} & & \multicolumn{3}{c}{Voice and timing}\\
\cmidrule(lr){2-4}\cmidrule(lr){6-8}
Configuration & All & Expression & Other & CER & SIM & Rate & Quiet\\
\midrule
\input{all_runs.tex}
\end{tabular}
\end{table}

The suffix \texttt{ep} identifies a zero-based epoch and \texttt{step} identifies a training step. For VoxCPM2, \texttt{ref} indicates reference conditioning, \texttt{prompt} indicates prompt continuation and \texttt{nolora} denotes the run without adapter weights. Table~\ref{tab:all} uses only the common prompts, so the numbers differ from historical summaries that also include eight video excerpts.
\clearpage
\section{Computing resources and training recipes}
\label{app:compute}

Each stage in Table~\ref{tab:compute} used one NVIDIA GPU. Device names and memory capacities come from execution logs. Durations are approximate wall times recorded in the original experiment report. The Qwen v3 job includes synthesis and scoring, whereas the other Qwen entries describe training. These estimates exclude failed attempts and cannot support an efficiency ranking.

\begin{table}[h]
\centering
\caption{Hardware and reported duration by stage. Batch entries of the form $b\times a$ denote microbatch size and gradient accumulation. A dash indicates a preprocessing stage.}
\label{tab:compute}
\small
\begin{tabular}{llllr}
\toprule
Stage & GPU (GB) & Schedule & Batch & Time \\
\midrule
Initial audit & RTX 3090 (24) & 1,825 clips & --- & 5 min \\
Expansion & A100 (80) & 80 source files & --- & 10 min \\
Qwen v2 & A100 (40) & 6 epochs & $8\times4$ & 9.9 min \\
Qwen v3, incl. evaluation & A100 (40) & 6 epochs & $8\times4$ & 39 min \\
Qwen v4 & A100 (80) & 5 epochs & $8\times4$ & 24 min \\
VoxCPM2 v2 & A100 (80) & 1,200 steps & $4\times4$ & 38 min \\
Kokoro stage 1 & A100 (80) & 8 epochs & 16 & 1.3 h \\
Kokoro stage 2 & A100 (40) & 5 epochs & 4 & 3.9 h \\
\bottomrule
\end{tabular}
\end{table}

\paragraph{Corpus filtering.}
The expanded manifest builder keeps clips lasting 1.8--18 seconds, with at least 12 characters, 6--26 characters/s and speaker similarity of at least 0.90 when available. For new clips it requires a signal-to-noise ratio of 24--75 dB when available and a character error rate at most 0.36 against the French XLSR-53 recognizer. For older clips the threshold is 0.45, with an additional exclusion above 0.32 if the original and Whisper transcripts differ by more than 0.18. Unpunctuated clips with abrupt cuts at both ends are excluded. The initial curation removed 84 clips. Of 3,426 new candidates, 252 were excluded and 3,174 entered the expanded training set.

\paragraph{Qwen3-TTS.}
The initial run used the 12-Hz 1.7B base model for five epochs at $2\times10^{-6}$. The curated trainer uses BF16, scaled dot-product attention, AdamW with weight decay 0.01, gradient norm clipping at 1.0 and cosine decay after a warm-up of 10\% of scheduled optimizer steps (minimum ten steps). The v2 recording lasts 10.32 seconds. Version 3 returns to the initial 21.8-second recording and v4 selects a 9.295-second clip from the expanded corpus. The archived trainer explicitly switches the speaker encoder to evaluation mode. The report dates this change to v3, but a separate snapshot of the v2 implementation was unavailable.

\paragraph{VoxCPM2.}
The initial run used 1,000 steps, batches of two accumulated eight times and no projection adapters. The v2 recipe enables adapters for the language model, diffusion transformer and projections with rank and scale parameter $\alpha$ both 32, dropout 0.05, weight decay 0.01 and 100 warm-up steps. It clips gradient norms at 1.0 and evaluates every 200 steps. Input and output sample rates are 16 and 48 kHz, respectively.

\paragraph{Kokoro.}
After memory failures, the second stage ran with batch size four and a joint training start at epoch index one. Its configuration sets the batch fraction to 0.25, the main and fine-tuning learning rates to $10^{-4}$ and the BERT rate to $10^{-5}$. Extraction ran separately after a missing audio dependency interrupted the combined job. The evaluation job successfully produced all five sets of outputs.

\clearpage
\section{Reproducing the speech evaluation}
\label{app:replay}

\paragraph{Synthesis settings.}
Qwen uses French custom-voice generation with speaker identifier \texttt{psw}, BF16 and scaled dot-product attention. The script resets the PyTorch seed to 42 for each utterance. Other decoding parameters inherit library defaults. VoxCPM2 uses seed 42, guidance 2.0 and ten inference steps. For the curated reference and continuation conditions, the evaluation job selects the 10.32-second recording. Continuation also supplies its transcript. Kokoro uses the French pipeline at speed 1.0.

\paragraph{Shared Kokoro conditioning.}
All five checkpoints use one voice profile extracted with the second-stage epoch 4 checkpoint and the stage-one epoch 6 style encoder. The extractor samples 200 files without replacement from 3,426 sorted filenames with Python's random seed 42. A reconstruction from the current directory and manifests found 190 sampled identifiers in the training set and ten outside the retained set. None matched validation or reserved clip identifiers. Thus the conditioning pool extends beyond the filtered training manifest. The five results compare model weights with shared conditioning derived partly from the final epoch. They do not measure performance available at each epoch in isolation.

\paragraph{Recognition and speaker scoring.}
The scorer averages channels and resamples audio to 16 kHz. Whisper large-v3-turbo transcribes in French without sampling, in batches of eight with a 220-token output limit. The fixed prompt, including terms that also occur in the evaluation, is reproduced below.

\begin{quote}
\itshape Bonjour, bienvenue sur votre chaîne YouTube MathsPSW. Maths pé esse double vé, vecteur AB, AC, BC, B prime, C prime, un demi, deux tiers, x au carré, dans R.
\end{quote}

The scorer applies domain corrections to both texts, replaces hyphens with spaces, removes punctuation and collapses whitespace. Word distance uses whitespace tokens. Character distance includes spaces. Both use unit edit costs and divide by the corresponding reference length. WavLM uses at most the first 15 seconds of each recording. We normalize each embedding to unit length and normalize the mean reference embedding again before computing the dot product.

\paragraph{Software provenance.}
The available Python 3.12 Qwen environment contains PyTorch 2.15.0, Transformers 4.57.3 and qwen-tts 0.1.1. The VoxCPM and scoring environment contains PyTorch 2.15.0 and Transformers 5.26.0. The Kokoro synthesis environment contains PyTorch 2.6.0 and Misaki 0.9.4. These observations describe the environments at the time of this audit. Historical dependency locks, exact weight revisions, all training seeds and complete timing records were unavailable.

\paragraph{Scope of the analysis archive.}
Run \texttt{python3 verify\_transcripts.py} to recompute the 592 matched word and character error rates from reference texts and recognition hypotheses. Run \texttt{python3 analyze\_prompts.py} to regenerate the figures, paired comparisons and complete results table with NumPy and Matplotlib. Both steps run on CPU. The archive includes the training curves, normalized scoring procedure and stored acoustic measurements. The original recordings and personalized weights remain private. Independent synthesis, re-training and acoustic measurements from raw waveforms therefore require additional access.
\end{document}

%% file: paired.tex
v3 $-$ Initial & -2.91 & [-5.95, -0.60] & 4 & 0.125 & -0.0013 & +0.03 & -0.007 \\
v2 $-$ Initial & -2.77 & [-5.84, -0.33] & 4 & 0.125 & -0.0175 & -1.65 & +0.069 \\
v3 $-$ v2 & -0.13 & [-0.89, 0.49] & 2 & 1.000 & +0.0162 & +1.69 & -0.076 \\
v3 $-$ Vox & -1.16 & [-2.43, -0.19] & 4 & 0.125 & +0.0269 & +1.27 & -0.038 \\
v2 $-$ Vox & -1.03 & [-2.25, -0.16] & 4 & 0.125 & +0.0107 & -0.42 & +0.037 \\
v4 $-$ v3 & +0.30 & [0.00, 0.89] & 1 & 1.000 & +0.0104 & -0.16 & +0.066 \\
v4 $-$ v2 & +0.16 & [0.00, 0.49] & 1 & 1.000 & +0.0265 & +1.52 & -0.010 \\
v4 $-$ Initial & -2.61 & [-5.71, 0.00] & 3 & 0.250 & +0.0091 & -0.13 & +0.059 \\
K $-$ Vox & -0.23 & [-1.73, 1.21] & 3 & 0.750 & +0.0265 & -0.83 & +0.054 \\
K $-$ v4 & +0.64 & [-0.33, 2.04] & 3 & 0.500 & -0.0107 & -1.93 & +0.027 \\
\bottomrule

%% file: all_runs.tex
\texttt{kokoro\_v4\_ep0} & 2.06 & 3.57 & 0.89 & 0.79 & 0.9680 & 15.81 & 0.289 \\
\texttt{kokoro\_v4\_ep1} & 2.00 & 3.89 & 0.53 & 0.83 & 0.9672 & 15.78 & 0.335 \\
\texttt{kokoro\_v4\_ep2} & 1.91 & 3.68 & 0.53 & 0.88 & 0.9712 & 14.99 & 0.335 \\
\texttt{kokoro\_v4\_ep3} & 1.74 & 3.30 & 0.53 & 0.68 & 0.9687 & 14.60 & 0.343 \\
\texttt{kokoro\_v4\_ep4} & 1.85 & 3.55 & 0.53 & 0.69 & 0.9656 & 14.95 & 0.305 \\
\texttt{qwen\_base\_ep0} & 2.02 & 2.52 & 1.64 & 0.87 & 0.9658 & 16.77 & 0.258 \\
\texttt{qwen\_base\_ep2} & 2.83 & 3.27 & 2.49 & 1.01 & 0.9727 & 16.98 & 0.256 \\
\texttt{qwen\_base\_ep4} & 3.72 & 1.85 & 5.17 & 1.91 & 0.9704 & 16.67 & 0.257 \\
\texttt{qwen\_v2\_ep2} & 1.90 & 2.76 & 1.23 & 0.76 & 0.9511 & 14.99 & 0.327 \\
\texttt{qwen\_v2\_ep3} & 1.90 & 2.07 & 1.76 & 0.78 & 0.9522 & 15.13 & 0.315 \\
\texttt{qwen\_v2\_ep4} & 0.94 & 1.47 & 0.53 & 0.34 & 0.9529 & 15.01 & 0.326 \\
\texttt{qwen\_v2\_ep5} & 2.06 & 1.47 & 2.51 & 0.79 & 0.9536 & 15.09 & 0.323 \\
\texttt{qwen\_v3\_ep2} & 2.30 & 2.55 & 2.12 & 0.96 & 0.9707 & 16.84 & 0.248 \\
\texttt{qwen\_v3\_ep3} & 0.81 & 1.85 & 0.00 & 0.44 & 0.9691 & 16.70 & 0.250 \\
\texttt{qwen\_v3\_ep4} & 1.37 & 2.44 & 0.53 & 0.49 & 0.9640 & 16.69 & 0.259 \\
\texttt{qwen\_v3\_ep5} & 2.39 & 2.44 & 2.35 & 1.19 & 0.9672 & 16.65 & 0.249 \\
\texttt{qwen\_v4\_ep1} & 1.25 & 2.17 & 0.53 & 0.32 & 0.9748 & 16.78 & 0.300 \\
\texttt{qwen\_v4\_ep2} & 1.11 & 1.85 & 0.53 & 0.43 & 0.9794 & 16.53 & 0.316 \\
\texttt{qwen\_v4\_ep3} & 1.25 & 2.17 & 0.53 & 0.32 & 0.9780 & 17.15 & 0.297 \\
\texttt{qwen\_v4\_ep4} & 1.31 & 1.85 & 0.89 & 0.47 & 0.9799 & 16.75 & 0.315 \\
\texttt{voxcpm\_base\_step1000} & 3.25 & 5.13 & 1.80 & 2.12 & 0.9611 & 16.75 & 0.285 \\
\texttt{voxcpm\_base\_step1000\_prompt} & 4.01 & 5.74 & 2.67 & 2.32 & 0.9722 & 18.71 & 0.230 \\
\texttt{voxcpm\_base\_step1000\_ref} & 4.66 & 7.15 & 2.73 & 2.54 & 0.9693 & 18.69 & 0.239 \\
\texttt{voxcpm\_base\_step250} & 3.46 & 6.96 & 0.74 & 2.34 & 0.9475 & 17.40 & 0.283 \\
\texttt{voxcpm\_base\_step500} & 2.63 & 6.02 & 0.00 & 1.96 & 0.9596 & 15.86 & 0.296 \\
\texttt{voxcpm\_base\_step750} & 3.38 & 2.28 & 4.23 & 1.84 & 0.9607 & 17.69 & 0.250 \\
\texttt{voxcpm\_nolora\_ref} & 3.04 & 2.25 & 3.66 & 1.58 & 0.9717 & 18.93 & 0.232 \\
\texttt{voxcpm\_v2\_step1000} & 2.03 & 4.04 & 0.46 & 1.21 & 0.9682 & 18.80 & 0.241 \\
\texttt{voxcpm\_v2\_step1000\_prompt} & 3.19 & 2.98 & 3.36 & 2.03 & 0.9470 & 15.57 & 0.288 \\
\texttt{voxcpm\_v2\_step1000\_ref} & 1.48 & 2.28 & 0.86 & 1.05 & 0.9594 & 17.74 & 0.269 \\
\texttt{voxcpm\_v2\_step1200} & 2.50 & 5.13 & 0.46 & 2.05 & 0.9659 & 19.00 & 0.224 \\
\texttt{voxcpm\_v2\_step1200\_ref} & 2.71 & 2.98 & 2.50 & 1.78 & 0.9539 & 18.88 & 0.249 \\
\texttt{voxcpm\_v2\_step400} & 4.07 & 6.54 & 2.14 & 2.18 & 0.9574 & 18.46 & 0.225 \\
\texttt{voxcpm\_v2\_step600} & 4.82 & 5.79 & 4.07 & 4.06 & 0.9595 & 17.53 & 0.262 \\
\texttt{voxcpm\_v2\_step800} & 2.16 & 3.41 & 1.19 & 1.09 & 0.9620 & 18.74 & 0.251 \\
\texttt{voxcpm\_v2\_step800\_prompt} & 1.97 & 2.63 & 1.45 & 1.26 & 0.9422 & 15.43 & 0.289 \\
\texttt{voxcpm\_v2\_step800\_ref} & 2.12 & 4.17 & 0.53 & 1.12 & 0.9568 & 18.38 & 0.258 \\
\bottomrule